\documentclass[lettersize,journal]{IEEEtran}
\usepackage{amsmath,amsfonts}
\usepackage{algorithmic}
\usepackage{algorithm}
\usepackage{array}
\usepackage[caption=false,font=normalsize,labelfont=sf,textfont=sf]{subfig}
\usepackage{textcomp}
\usepackage{stfloats}
\usepackage{url}
\usepackage{verbatim}
\usepackage{graphicx}
\usepackage{cite}

\usepackage{subcaption}
\usepackage{multirow}
\usepackage{amsmath}
\usepackage{amsfonts}

\usepackage[table]{xcolor}
\definecolor{grey}{RGB}{211,211,211}
\usepackage{booktabs}

\usepackage{orcidlink}
\usepackage{makecell}

\newcommand{\ie}{\textit{i}.\textit{e}., }
\newcommand{\eg}{\textit{e}.\textit{g}., }
\newcommand{\vs}{\textit{vs}. }
\newcommand{\mname}{DeWM}

\begin{document}

\title{Decoupled Latent Dynamics for Reconstruction-Free World Models}

\author{
Jiahua Ma\textsuperscript{\normalsize\orcidlink{0009-0006-6357-5284}}\IEEEmembership{,~Student Member,~IEEE}, 
Qibin Hu\textsuperscript{\normalsize\orcidlink{0009-0006-1902-8451}}\IEEEmembership{,~Student Member,~IEEE}, 
Yiran Qin\textsuperscript{\normalsize\orcidlink{0009-0008-4561-0685}}\IEEEmembership{,~Graduate Student Member,~IEEE},
Xuyang Li\textsuperscript{\normalsize\orcidlink{0000-0002-1790-9451}}\IEEEmembership{,~Member,~IEEE}, 
Wangxin Liu\textsuperscript{\normalsize\orcidlink{0009-0003-3682-380X}}\IEEEmembership{,~Member,~IEEE}, 
Yulan Guo\textsuperscript{\normalsize\orcidlink{0000-0001-7051-841X}}\IEEEmembership{,~Senior Member,~IEEE}, \\
and Ruimao Zhang\textsuperscript{\normalsize\orcidlink{0000-0001-9511-7532}}\IEEEmembership{,~Senior Member,~IEEE}
\thanks{Jiahua Ma, Qibin Hu, Yulan Guo and Ruimao Zhang are with the School of Electronics and Communication Engineering, Sun Yat-sen University, Shenzhen, China, 518107. (e-mail: majh55@mail2.sysu.edu.cn; huqb@mail2.sysu.edu.cn; guoyulan@sysu.edu.cn; zhangrm27@mail.sysu.edu.cn.)}
\thanks{Yiran Qin is with the School of Data Science, Chinese University of Hong Kong, Shenzhen, China, 518172. (e-mail: yiranqin@link.cuhk.edu.cn)}
\thanks{Xuyang Li is with the Guangzhou Institute of Technology at Xidian University, Guangdong, China, 510555. (e-mail: lixuyang01@xidian.edu.cn)}
\thanks{Wangxin Liu is with the Sunnymist World, Shanghai, China, 200240. (e-mail: wangxin.liu@outlook.com)}
\thanks{This work has been submitted to the IEEE for possible publication. Copyright may be transferred without notice, after which this version may no longer be accessible.}
}



\maketitle

\begin{abstract}
JEPA-based latent world models enable efficient planning by predicting compact future representations without pixel-level reconstruction. However, existing approaches typically apply a uniform next-latent-state prediction mechanism to predictive factors with different temporal properties. This tends to favor globally predictive features at the expense of fine-grained spatial information, producing rollouts that remain globally coherent but are inaccurate in local geometry and spatial configuration.
We propose \mname{} (\textbf{De}coupled Latent \textbf{W}orld \textbf{M}odel), a reconstruction-free world model designed to organize the predictive factors into functionally distinct latent components and separately model their transitions according to their respective temporal properties. Specifically, \mname{} functionally decomposes the predictive latent state into a task-state component and a spatial-detail component. The former captures smooth macroscopic task progression, whereas the latter preserves local geometric relations and event-sensitive spatial changes.
Subsequently, \mname{} introduces a component-specialized predictor comprising two separate latent velocity-field branches. The \emph{Task-State Evolution Branch} places greater emphasis on velocity matching to capture smooth task evolution, whereas the \emph{Spatial-Detail Transition Branch} prioritizes the accuracy of the integrated next state to preserve fine-grained spatial transitions. During deployment, this functional decomposition further enables configurable \emph{Event--Evolution Planning Modes}, through which we can manually specify task-dependent preferences between fine-grained spatial fidelity and coherent task evolution without retraining. Experiments across navigation, manipulation, and continuous-control benchmarks show that \mname{} improves spatially sensitive planning while maintaining competitive performance on general dynamics tasks.
\end{abstract}


\section{Introduction}
\begin{figure*}[t!]
\centering
\includegraphics[width=\linewidth]{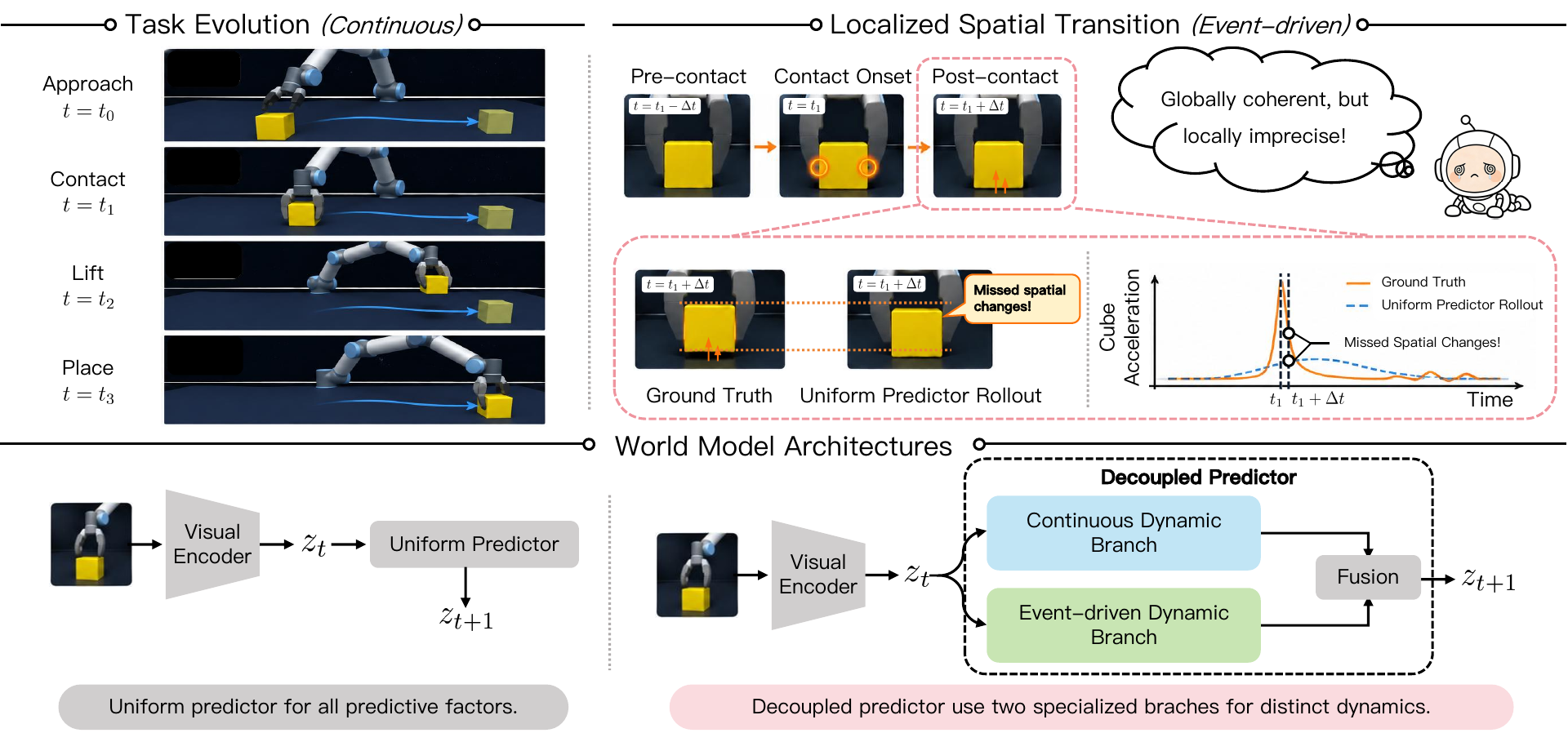}
\caption{\textbf{Motivation for \mname{}.}
Predictive factors in embodied environments exhibit heterogeneous temporal characteristics: task-level evolution is relatively continuous, whereas localized spatial transitions, particularly those induced by physical contact, are event-driven and can occur abruptly. A uniform predictor models these heterogeneous factors using a shared dynamics mechanism, potentially yielding predictions that are globally coherent but locally imprecise. To this end, \mname{} decomposes predictive representations, and employs specialized dynamics branches to capture continuous task evolution and event-sensitive spatial transitions, respectively.}
\label{fig:intro}
\end{figure*}
\IEEEPARstart{R}ecent JEPA-based world models~\cite{zhou2024dino,garrido2024learning,assran2023selfsupervisedlearningimagesjointembedding,assran2025v,sobalstress,nam2026causal,maes2026leworldmodel} have demonstrated that effective latent dynamics can be learned by directly predicting future representations, without requiring pixel-level reconstruction. By mapping observations into compact predictive embeddings, these models reduce the computational burden of future prediction while retaining task-related information.
Despite their efficiency, existing JEPA-based world models typically compress heterogeneous predictive factors with different temporal properties into a single compact latent representation and model their transition through a next-latent-state prediction mechanism, as shown in Fig.~\ref{fig:intro}. Such uniform treatment may bias the learned representation toward globally predictive features while weakening fine-grained spatial information (\ie local geometric relations and event-sensitive cues), which
is particularly problematic for robotic manipulation requiring both coherent task progression and accurate localized spatial reasoning. This motivates a natural question: \emph{how can heterogeneous predictive factors be functionally organized and modeled with dynamics suited to their distinct temporal properties in reconstruction-free JEPA-based world models?}

To this end, we propose \mname, a reconstruction-free framework that functionally decomposes the predictive latent state into a task-state component and a spatial-detail component respectively, and separately models their transitions aligned with their respective temporal properties. Specifically, the task-state component captures global task progression and macroscopic physical evolution, whose temporal evolution is generally coherent. In contrast, the spatial-detail component preserves fine-grained geometric relations and event-sensitive changes (\ie contact). Because such changes are often temporally localized and non-smooth, accurately predicting the resulting latent state is more important than modeling their intermediate latent evolution.

In practice, \mname{} comprises a shared ViT-based visual encoder and a next-latent-state predictor. The encoder maps each observation to a global \texttt{[CLS]} token and a sequence of local patch tokens, which are separately projected into a low-dimensional task-state component and spatial-detail component. The predictor models the action-conditioned transitions of both components through two separate latent velocity-field branches. Each branch predicts the latent velocity of its associated component, which is numerically integrated to obtain the corresponding next latent component.
Within this framework, the \emph{Task-State Evolution Branch} is governed by \emph{process-oriented dynamics}: velocity matching emphasizes  macroscopic evolution consistency, while integrated outcome attraction anchors the resulting transition to the target task-state component. In contrast, the \emph{Spatial-Detail Transition Branch} is governed by \emph{outcome-oriented dynamics}: stronger integrated outcome attraction emphasizes the accuracy of predicted spatial-detail outcome, while weaker velocity matching is retained as a temporal coherence constraint. 
%
Finally, separate SigReg. regularization is further applied to these two components to maintain their distinct statistical structures. 

During deployment, the functional decomposition also exposes a configurable inference-time property, which we term \emph{Event--Evolution Planning Modes}. A scalar coefficient modulates the contribution of the spatial-detail component, allowing the planner to operate under different preferences between macroscopic evolution consistency and fine-grained spatial reasoning. This provides a practical means of adjusting planning preferences without retraining: contact-rich or spatially demanding tasks can adopt an event-enhanced mode, whereas tasks requiring motion consistency can adopt an evolution-focused mode. Such component-level control is difficult to achieve in existing JEPA-based world models, whose representations do not expose functionally distinct factors for independent adjustment.





Our \textbf{contributions} are summarized as follows: \textbf{1)} We propose \mname{}, a reconstruction-free latent world model that organizes heterogeneous predictive factors to functionally distinct components, enabling representations to capture both coherent task progression and fine-grained spatial information. \textbf{2)} We introduce a component-specialized predictor comprising two separate latent velocity-field branches. The \emph{Task-State Evolution Branch} emphasizes \emph{process-oriented} velocity matching, whereas the \emph{Spatial-Detail Transition Branch} prioritizes \emph{outcome-oriented} integrated accuracy, aligning their transition objectives with the distinct temporal properties of the two components.
\textbf{3)} Extensive experiments across navigation, manipulation, and continuous-control benchmarks demonstrate that our \mname{} improves event-sensitive planning while preserving general dynamics modeling capacity.

\section{Related Work}
\subsection{Latent World Models}

World models~\cite{finn2017deep,ha2018worldmodels,kaiser2019model,schrittwieser2020mastering,bruce2024genie,hafner2019dream,hafner2019learning,hafner2020dreamerv2,hafner2025dreamerv3} learn predictive environment dynamics to support reasoning, planning, and control. Early approaches commonly relied on generative objectives that reconstruct future observations or model their likelihoods~\cite{micheli2022transformers,NEURIPS2024_6bdde037}. Although effective, such objectives are computationally demanding and may allocate substantial modeling capacity to visual details irrelevant to control. JEPA-based models instead learn predictive representations by predicting targets in latent space~\cite{assran2023selfsupervisedlearningimagesjointembedding,bardes2024revisiting}. This reconstruction-free paradigm has been extended to action-conditioned world modeling for visual planning~\cite{sobalstress,zhou2024dino,maes2026leworldmodel,assran2025v,nam2026causal}.
%
Recent studies further investigate how predictive factors can be organized within the latent space. Sub-JEPA~\cite{zhao2026subjepa} applies Gaussian regularization over multiple random subspaces, relaxing the full-space isotropic prior while retaining its anti-collapse effect. SD-JEPA~\cite{thil2026subspace} decomposes the representation into orthogonal progression and content subspaces, and assigns them distinct objectives. While these approaches explore different forms of representation structuring, our work goes a step further by organizing predictive factors according to their distinct temporal properties and explicitly specializing their dynamics.

\subsection{Spatial Representations for Robotic Dynamics}
Successful robotic manipulation requires representations that preserve fine-grained spatial information (\eg geometric relationships and object configurations). Early approaches such as Dense Object Nets~\cite{florence2018denseobjectnets} learn dense visual descriptors for object-centric manipulation, while Transporter Networks~\cite{zeng2021transporter} preserve spatial structure through feature transport to infer manipulation-relevant displacements. CLIPort~\cite{shridhar2022cliport} further combines semantic and spatial pathways to support language-conditioned manipulation, and Where2Act~\cite{mo2021where2act} predicts localized actionable information for interacting with articulated objects.
Besides, recent approaches incorporate explicit 3D structure into robotic representations, such as Perceiver-Actor~\cite{shridhar2023peract} and VoxPoser~\cite{huang2023voxposer}. Complementary efforts investigate general-purpose visual representations for robotic control, including masked visual pre-training~\cite{xiao2022mvp}, R3M~\cite{nair2023r3m}, and value-implicit visual pre-training~\cite{ma2023vip}.

These studies demonstrate the importance of preserving spatial structure for manipulation. However, retaining spatial information alone does not explicitly characterize how different visual factors evolve under action-conditioned transitions. \mname{} therefore compresses global and patch-level ViT features into low-dimensional task-state and spatial-detail components, and models their transitions using component-specialized dynamics. Our focus is thus not merely on retaining additional spatial information, but on explicitly modeling the evolution of functionally distinct predictive representations within a reconstruction-free world model.

\subsection{Flow Matching for Latent Dynamics}
Flow matching learns continuous velocity fields along prescribed transition paths~\cite{lipman2022flow,liu2022flow,tong2023improving,albergo2023building,albergo2025stochastic}. Extensions such as Riemannian Flow Matching generalize velocity-field learning to non-Euclidean geometries~\cite{chen2024flowgeometry}. These developments provide a flexible framework for learning continuous-time transformations through direct velocity supervision, without requiring explicit likelihood evaluation through numerical integration during training.
Flow-based generative modeling has been applied to image, video, and action generation~\cite{dao2023flow,Murillo-GonzálezA-RSS-25,li2026causal,tian2026vt,ye2026gigaworld}. Despite these advances, how to organize and supervise heterogeneous predictive factors within a unified latent dynamics model remains an important question. \mname{} addresses this issue by associating distinct component with a different balance of process fidelity and outcome fidelity. Within this formulation, \emph{process-oriented} dynamics emphasize coherent macroscopic task evolution, whereas \emph{outcome-oriented} dynamics prioritize accurate fine-grained spatial transitions.

\begin{figure*}[t!]
\centering
\includegraphics[width=\linewidth]{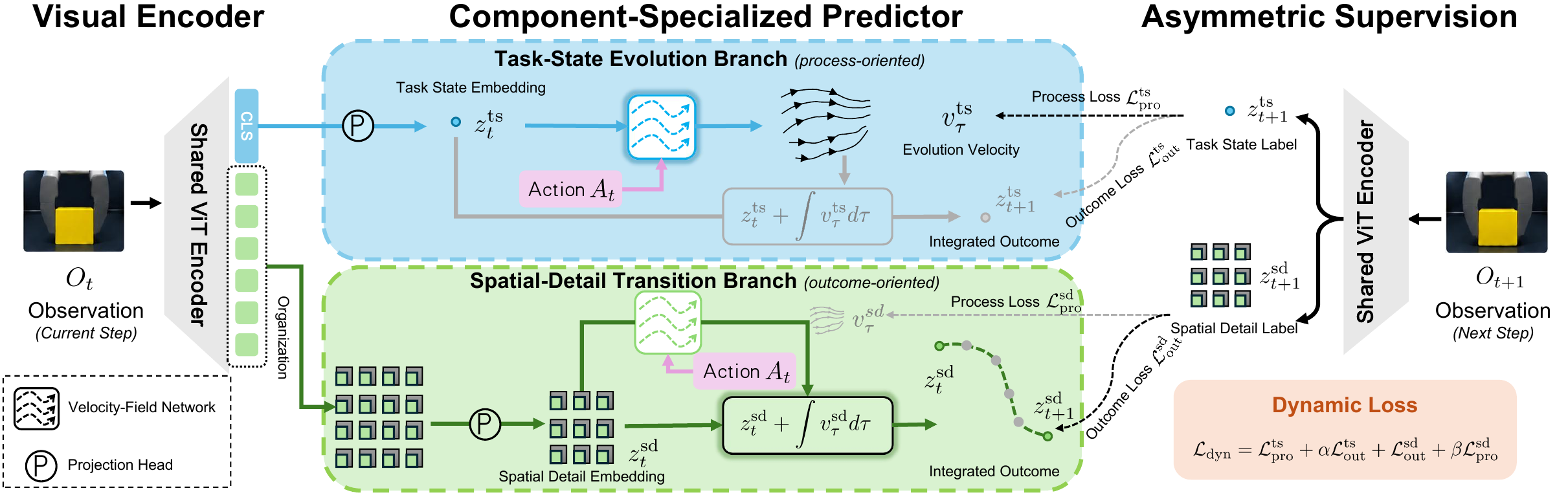}
\caption{\textbf{Overview of our \mname}. Given consecutive observations $O_t$ and $O_{t+1}$, a shared ViT encoder extracts the global \texttt{[CLS]} token and local patch tokens, which are projected into a compact task-state embedding $z_t^{\mathrm{ts}}$ and a spatial-detail embedding $z_t^{\mathrm{sd}}$, respectively. The two components are evolved through action-conditioned latent velocity fields and numerically integrated to obtain their predicted next-step latent components $\hat{z}_{t+1}^{\mathrm{ts}}$ and $\hat{z}_{t+1}^{\mathrm{sd}}$. The \emph{Task-State Evolution Branch} places greater emphasis on process fidelity, encouraging faithful modeling of smooth macroscopic task evolution, whereas the \emph{Spatial-Detail Transition Branch} places greater emphasis on outcome fidelity, anchoring the integrated transition to fine-grained spatial changes. Observation $O_{t+1}$ provides the corresponding velocity and next-latent-state target for supervision.}
\label{fig:overview}
\end{figure*}

\section{Method}
Within a reconstruction-free world-modeling framework, our goal is to organize the predictive latent state into functionally distinct components and separately model their respective transitions. This enables the world model to capture both coherent macroscopic task evolution and accurate fine-grained spatial changes for goal-conditioned planning.

\subsection{Framework Overview}
As illustrated in Fig.~\ref{fig:overview}, \mname{} follows an action-conditioned JEPA-based framework consisting of a ViT-based visual encoder $\mathcal{E}_{\phi}$, an action encoder $\mathcal{E}_{a}$, and a component-specialized latent predictor $\Phi_{\theta}$. Given an input pair $(O_t,A_t)$, the visual encoder $\mathcal{E}_{\phi}$ extracts global and local visual features from the observations $O_t$, which are subsequently projected into two functionally distinct latent components: a task-state component $z_t^{\mathrm{ts}}$ and a spatial-detail component $z_t^{\mathrm{sd}}$ (Sec.~\ref{sec:functionally_decoupled_latent_representation}). 
The complete predictive latent state are defined as
\begin{equation}
z_t =
\left[
z_t^{\mathrm{ts}};
z_t^{\mathrm{sd}}
\right].
\label{eq:overall_latent_transition}
\end{equation}

The two components are then processed by the component-specialized latent predictor $\Phi_{\theta}$, which comprises two parallel branches. Each branch employs an independently parameterized velocity-field network to model transitions in its corresponding latent space. Specifically, the network predicts an action-conditioned latent velocity, which is numerically integrated to obtain the corresponding next-step latent component,
\begin{equation}
\begin{aligned}
\hat{z}_{t+1}^{\mathrm{ts}}
&=
\Phi_{\theta_{\mathrm{ts}}}^{\mathrm{ts}}
\left(z_t^{\mathrm{ts}},\mathcal{E}_{a}(A_t)\right), \\
\hat{z}_{t+1}^{\mathrm{sd}}
&=
\Phi_{\theta_{\mathrm{sd}}}^{\mathrm{sd}}
\left(z_t^{\mathrm{sd}},\mathcal{E}_{a}(A_t)\right),
\end{aligned}
\label{eq:component_transitions}
\end{equation}
where $\theta_{\mathrm{ts}}$ and $\theta_{\mathrm{sd}}$ denote the parameters of the respective velocity-field networks, and the action encoder $\mathcal{E}_{a}$ is shared across the two branches. Although both branches follow the same velocity-field formulation, they differ in their relative emphasis on process-level velocity matching and integrated outcome supervision. Specifically, the \emph{Task-State Evolution Branch} places greater emphasis on process fidelity to capture coherent macroscopic task evolution, whereas the \emph{Spatial-Detail Transition Branch} prioritizes outcome fidelity to accurately predict fine-grained spatial transitions.
The predictions from the two branches are then concatenated to form the joint next-step latent representation, \ie
\begin{equation}
\hat{z}_{t+1}
=
\left[
\hat{z}_{t+1}^{\mathrm{ts}};
\hat{z}_{t+1}^{\mathrm{sd}}
\right].
\label{eq:overall_transition}
\end{equation}

The resulting world model is trained entirely in latent space, without requiring pixel-level reconstruction. Furthermore, this functional decomposition enables inference-time control over the relative contributions of the two components during goal-conditioned planning (Sec.~\ref{sec:goal_conditioned_planning}).

\subsection{Functionally Decoupled Latent Representation}
\label{sec:functionally_decoupled_latent_representation}
The ViT encoder $\mathcal{E}_{\phi}$ extracts both global semantic information and localized spatial features from an observation $O_t$,
\begin{equation}
\left[
h_t^{\texttt{[CLS]}},
H_t
\right]
=
\mathcal{E}_{\phi}(O_t),
\label{eq:visual_encoding}
\end{equation}
where $h_t^{\texttt{[CLS]}}$ denotes the global \texttt{[CLS]} token and $H_t$ represents the spatially organized patch-token features. In this paper, we use ViT-Tiny as the visual encoder, yielding a $16\times16$ grid of 256 patch tokens.

\subsubsection{Task-State Component}
The \texttt{[CLS]} token provides a compact summary of the observation and is therefore used to construct the task-state component. Specifically, a projection head $g$ maps this feature into a 192-dimensional embedding,
\begin{equation}
z_t^{\mathrm{ts}}
=
g\left(h_t^{\texttt{[CLS]}}\right)\in\mathbb{R}^{192}.
\label{eq:task_state_representation}
\end{equation}
The projection head consists of a two-layer MLP with batch normalization and GELU activation. By summarizing global visual information into a compact representation, $z_t^{\mathrm{ts}}$ captures task progression and macroscopic physical evolution. It thus provides a global state description for evaluating whether a candidate action sequence drives the system coherently toward the desired goal.

\subsubsection{Spatial-Detail Component}
In contrast to the global task-state component, the spatial-detail component is designed to preserve localized geometric relationships that may be suppressed by global feature aggregation. To this end, we retain the spatial organization of the ViT patch tokens and transform them into a compact spatial representation.
Specifically, the patch-token sequence is first reshaped into its original two-dimensional arrangement and reduced from a $16\times16$ grid to a $4\times4$ grid through fixed average pooling, \ie
\begin{equation}
\bar H_t
=
\operatorname{AvgPool}_{4\times4}
\left(
\operatorname{Reshape}_{16\times16}(H_t)
\right).
\label{eq:spatial_pooling}
\end{equation}
A point-wise projection head $g^\prime$ is then applied independently to each pooled spatial feature, \ie
\begin{equation}
r_t(i,j)
=
g^\prime\left(\bar H_t(i,j)\right),
\qquad
r_t\in\mathbb{R}^{4\times4\times8}.
\label{eq:spatial_projection}
\end{equation}
The projection head is implemented as a two-layer MLP with layer normalization and GELU activation. The resulting spatial feature grid is flattened to obtain the spatial-detail component,
\begin{equation}
z_t^{\mathrm{sd}}
=
\operatorname{Flatten}(r_t)
\in\mathbb{R}^{128}.
\label{eq:spatial_detail_representation}
\end{equation}
This component retains an explicit spatial indexing structure, enabling it to preserve localized geometric relationships and event-sensitive spatial transitions, particularly those arising from physical contact and changes in object configurations.

The complete latent representation is obtained by concatenating the two components, \ie
\begin{equation}
z_t =
[z_t^{\mathrm{ts}};z_t^{\mathrm{sd}}]
\in\mathbb{R}^{320}.
\label{eq:complete_latent_representation}
\end{equation}
Although the two components are generated by separate projection heads, their learning is coupled through the shared ViT backbone. During joint training, gradients from the respective branches are backpropagated through their projection heads to the shared encoder, allowing both learning objectives to jointly shape the underlying visual representation while preserving component-specific projections.

\subsection{Component-Specialized Latent Dynamics}
\label{sec:component_specialized_latent_dynamics}
The task-state and spatial-detail components exhibit distinct temporal properties under action-conditioned state transitions. The former primarily captures macroscopic task progression, which generally evolves coherently across consecutive observations. And the latter preserves localized geometric configurations and event-sensitive spatial transitions. Such transitions may occur abruptly over short temporal intervals, resulting in less regular intermediate dynamics.
To accommodate these distinct temporal characteristics, we introduce a component-specialized predictor that models both components using action-conditioned latent velocity fields. While retaining a unified velocity-field formulation across the two branches, we differentiate their objectives through asymmetric process-level velocity matching and integrated outcome supervision.

\subsubsection{Action-Conditioned Latent Velocity Modeling}
For each component $c\in\{\mathrm{ts},\mathrm{sd}\}$, we independently parameterize an action-conditioned velocity-field network $\mathcal{V}_{\theta_c}^{c}$. 
First, we define a linear latent bridge between the encoded current and future representations (\ie $z_t^c$ and $z_{t+1}^c$), \ie
\begin{equation}
z_{t,\tau}^{c}
=
(1-\tau)z_t^c
+
\tau z_{t+1}^c,
\qquad
\tau\sim\mathcal{U}(0,1).
\label{eq:latent_bridge}
\end{equation}
%
%
The predicted velocity is consequently expressed as
\begin{equation}
v_{t,\tau}^{c}
=
\mathcal{V}_{\theta_c}^{c}
\left(
z_{t,\tau}^{c},
q_{t,\tau}^{c}
\right).
\label{eq:component_velocity_field}
\end{equation}
Here, $q_{t,\tau}^{c}$ is the conditioning representation, \ie
\begin{equation}
q_{t,\tau}^{c}
=
f_{\mathrm{cond}}^c
\left(
[\mathcal{E}_a(A_t);\gamma(\tau)]
\right),
\label{eq:velocity_conditioning}
\end{equation}
where $\gamma(\tau)$ denotes a sinusoidal time embedding and $f_{\mathrm{cond}}^c$ is a two-layer MLP with SiLU activations. 

\textbf{Implementation.}
The two velocity-field networks $\mathcal{V}_{\theta_c}^{c}$ are independently parameterized and operate on their corresponding latent dimensions, namely 192 for the \emph{Task-State Evolution Branch} and 128 for the \emph{Spatial-Detail Transition Branch}. Each velocity-field network comprises 6 causal Transformer blocks, following
a two-layer MLP 
to map its output back to the corresponding latent dimension.

\subsubsection{Process and Integrated Outcome Objectives}
The action-conditioned velocity field provides a continuous representation of the latent transition process. We first supervise this process by matching the predicted velocity to the target velocity defined by the latent bridge. For each component $c$, the process-level objective is formulated as
\begin{equation}
\mathcal{L}_{\mathrm{pro}}^c
=
\mathbb{E}_{t,\tau}
\left[
\left\|
v_{t,\tau}^{c}
-
u_t^c
\right\|_2^2
\right],
\label{eq:process_loss}
\end{equation}
where the corresponding target velocity $u_t^c$ is given by
\begin{equation}
u_t^c
=
\frac{\mathrm{d}z_{t,\tau}^{c}}{\mathrm{d}\tau}
=
z_{t+1}^c-z_t^c.
\label{eq:latent_velocity_target}
\end{equation}
This process objective encourages the velocity-field network to identify the action-conditioned evolution direction at sampled intermediate latent states. 

Since the ultimate purpose of the world model is to predict future states for planning, we additionally impose an integrated outcome objective on the resulting transition.
Starting from the current latent component $z_t^c$, we numerically integrate the predicted velocity field using $K$ Euler steps. The initial integration state, step size, and integration time are defined as
\begin{equation}
\hat z_{t,(0)}^{c}=z_t^c,
\qquad
\Delta\tau=\frac{1}{K},
\qquad
\tau_k=\frac{k}{K}.
\label{eq:euler_initialization}
\end{equation}
At each integration step, the predicted latent component is fed back into its corresponding velocity-field network $\mathcal{V}_{\theta_c}^{c}$ to estimate the local action-conditioned velocity, \ie
\begin{equation}
\begin{aligned}
\hat z_{t,(k+1)}^{c}
&=
\hat z_{t,(k)}^{c}
+
\Delta\tau\,
\mathcal{V}_{\theta_c}^{c}
\left(
\hat z_{t,(k)}^{c},
q_{t,(k)}^{c}
\right), \\
q_{t,(k)}^{c}
&=
f_{\mathrm{cond}}^c
\left(
[\mathcal{E}_a(A_t);\gamma(\tau_k)]
\right).
\end{aligned}
\label{eq:euler_integration}
\end{equation}
After $K$ integration steps, the resulting latent component defines the predicted one-step transition, \ie
\begin{equation}
\hat z_{t+1}^c
=
\hat z_{t,(K)}^{c}
=
\Phi_{\theta_c}^{c}(z_t^c,\mathcal{E}_{a}(A_t)).
\label{eq:integrated_transition}
\end{equation}
The corresponding integrated outcome objective directly matches this prediction $\hat z_{t+1}^c$ against the encoded future latent component $z_{t+1}^c$, \ie
\begin{equation}
\mathcal{L}_{\mathrm{out}}^c
=
\mathbb{E}_{t}
\left[
\left\|
\hat z_{t+1}^c-z_{t+1}^c
\right\|_2^2
\right].
\label{eq:outcome_loss}
\end{equation}
Here, the predicted outcome is obtained by repeatedly integrating the same velocity field used for process-level modeling. Consequently, the integrated outcome objective constrains the complete transition operator and evaluates the learned velocity field along its own predicted rollout.


\subsubsection{Asymmetric Dynamics Optimization.}

The two supervision objectives characterize complementary aspects of latent dynamics, but their relative importance differs according to the functional role of each component. For the task-state component, the intermediate evolution provides meaningful supervision for learning coherent macroscopic task progression. We therefore assign greater importance to process-level velocity matching, while retaining integrated outcome supervision to anchor the predicted transition to the future task state.
For the spatial-detail component, accurate prediction of the resulting spatial configuration is more critical, particularly when an action induces localized or event-sensitive changes. Its learning objective therefore places greater emphasis on the integrated outcome, while retaining a weaker process-level constraint to provide temporal guidance.
Accordingly, we formulate the joint dynamics objective as
\begin{equation}
\mathcal{L}_{\mathrm{dyn}}
=
\mathcal{L}_{\mathrm{pro}}^{\mathrm{ts}}
+
\alpha\mathcal{L}_{\mathrm{out}}^{\mathrm{ts}}
+
\mathcal{L}_{\mathrm{out}}^{\mathrm{sd}}
+
\beta\mathcal{L}_{\mathrm{pro}}^{\mathrm{sd}},
\label{eq:overall_loss}
\end{equation}
where $\alpha$ and $\beta$ control the relative contributions of the two complementary objectives. In this paper, we set $\alpha=\beta=0.05$.

Following~\cite{maes2026leworldmodel}, we additionally apply Sketch Isotropic Gaussian Regularization (SIGReg.) objectives to separately regularize the statistical distribution of each component.
The two regularization terms are combined as
\begin{equation}
\mathcal{L}_{\mathrm{reg}}
=
\mathcal{R}^{\mathrm{ts}}
+
\mathcal{R}^{\mathrm{sd}}.
\label{eq:joint_sigreg}
\end{equation}

The complete training objective is therefore
\begin{equation}
\mathcal{L}
=
\mathcal{L}_{\mathrm{dyn}}
+
\lambda\mathcal{L}_{\mathrm{reg}}.
\label{eq:complete_training_objective}
\end{equation}
In this paper, we set $\lambda=0.045$.

\subsection{Goal-Conditioned Planning}
\label{sec:goal_conditioned_planning}
During inference, the learned latent dynamics provide a predictive model for evaluating candidate action sequences without requiring future image reconstruction. Concretely, given the current latent state $z_t$ and a candidate action sequence with planning horizon $H$,
\begin{equation}
\mathbf{A}
=
(A_t,A_{t+1},\ldots,A_{t+H-1}),
\label{eq:action_sequence}
\end{equation}
the future latent trajectory is recursively generated using the component-specialized predictor, \ie
\begin{equation}
\hat z_{t+h+1}
=
\Phi_{\theta}(\hat z_{t+h},\mathcal{E}_{a}(A_{t+h})),
\qquad
\hat z_t=z_t,
\end{equation}
for $h=0,\ldots,H-1$.
We evaluate the candidate action sequence $\mathbf{A}$ by measuring the discrepancy between the predicted terminal latent state $\hat z_{t+H}$ and the corresponding goal representation $z_g = [z_g^{\mathrm{ts}};z_g^{\mathrm{sd}}]$.
The overall planning cost is then formulated as
\begin{equation}
\mathcal{J}\left(\mathbf{A}\right)
=
\mathcal{D}_{\mathrm{ts}}
\left(
\hat z_{t+H}^{\mathrm{ts}},
z_g^{\mathrm{ts}}
\right)
+
\eta
\mathcal{D}_{\mathrm{sd}}
\left(
\hat z_{t+H}^{\mathrm{sd}},
z_g^{\mathrm{sd}}
\right),
\label{eq:planning_objective}
\end{equation}
where the latent distance is defined as the dimension-normalized mean squared error, \ie
\begin{equation}
\mathcal{D}_c(x,y)
=
\frac{1}{d_c}\|x-y\|_2^2.
\label{eq:latent_distance}
\end{equation}
%

Based on the planning cost $\mathcal{J}\left(\mathbf{A}\right)$, we optimize the final action sequence $\mathbf{A}^{*}$ using the Cross-Entropy Method (CEM).

\textbf{Event--Evolution Planning Modes.}
Beyond providing latent predictions for conventional goal-conditioned planning, the functional decomposition of \mname{} enables an additional form of inference-time control: adjusting the relative importance of global task evolution and localized spatial configurations. This is achieved through the coefficient $\eta$ in Eq.~\eqref{eq:planning_objective}, without modifying or retraining the learned visual encoder or dynamics predictor.
Specifically, smaller values of $\eta$ place greater emphasis on the task-state component, encouraging the planner to prioritize coherent macroscopic task progression. In contrast, larger values increase the contribution of the spatial-detail component, leading the planner to place greater emphasis on fine-grained geometric configurations and event-sensitive spatial transitions. Based on these different preferences, we define three planning modes: an \emph{Evolution-Focused Mode} with $\eta=0$, an \emph{Event-Enhanced Mode} with $\eta=1$, and a \emph{Balanced Mode} with $\eta=0.25$, which serves as the default setting in our main experiments.
By modulating $\eta$ at inference time, \mname{} allows a learned world model to accommodate diverse planning requirements, ranging from globally coherent task execution to event-sensitive manipulation.

\section{Experiments}
\begin{table*}[t!]
    \centering
    \renewcommand{\arraystretch}{1.5}
    \caption{\textbf{Main Results} across diverse benchmarks, comparing the planning performance of \mname{} with existing baselines.}
    \label{tab:planning_performance}
    \resizebox{0.85\textwidth}{!}{
    \begin{tabular}{c c c c c c c c c c}
        \toprule[1pt]
        \multirow{2}{*}{Type} & \multirow{2}{*}{Method} & \multirow{2}{*}{Two-Room} & \multirow{2}{*}{Push-T} & \multicolumn{2}{c}{OGBench} & \multicolumn{3}{c}{DeepMind Control suite} & \multirow{2}{*}{Average} \\ \cmidrule(lr){5-6} \cmidrule(lr){7-9} 
        & & & & Cube & Scene & Reacher & Finger & Humanoid \\ \hline 
        \multirow{2}{*}{Policy Model} & GCIQL~\cite{kostrikov2021offline} & \textbf{100.00} & 20.00 & 64.00 & 57.00 & 1.67 & 83.00 & 27.00 & 50.38 \\
        & GCIVL~\cite{park2025ogbench} & \textbf{100.00} & 33.00 & 56.00  & 55.33 & 1.67 & 87.00 & \textbf{27.33}  & 51.48 \\ \hline 

        \multirow{5}{*}{World Model} & DINO-WM~\cite{zhou2024dino} & \textbf{100.00} & 74.00 & \textbf{86.00} & 54.33 & 79.00 & 87.00 & 20.00 & 71.48  \\
        
        & PLDM~\cite{sobalstress} & 97.00 & 78.00 & 65.00 & 52.33 & 78.00 & 88.00 & 18.67 & 68.14
        \\

        & LeWM~\cite{maes2026leworldmodel} & 84.33 & 84.67 & 67.33 & 49.67 & 82.67 & 88.67 & 18.33 & 67.95 \\ 
        
        & Sub-JEPA~\cite{zhao2026subjepa} & 95.00 & 89.00 & 76.33 & 50.67 & 84.00 & 87.67 & 19.33 & 71.71 \\ 
        
        & SD-JEPA~\cite{thil2026subspace} & 97.00 & 91.33 & 74.00 & 48.67 & 69.67 & 88.00 & 17.67 &  69.48  \\ 
        
        & \mname~(Ours) & 99.00 & \textbf{93.67} & \textbf{86.00} & \textbf{58.33} & \textbf{85.00} & \textbf{90.00} & 20.33 & \textbf{76.05} \\ 
        \bottomrule[1pt]
    \end{tabular}
    }
\end{table*}

\subsection{Experimental Setup}
\subsubsection{Benchmarks}
We evaluate \mname{} across different control regimes, covering navigation, manipulation, and continuous control. Specifically, \emph{Two-Room}~\cite{sobalstress} evaluates global navigation and task progression, while \emph{Push-T}~\cite{zhou2024dino} focuses on event-sensitive planar manipulation, where successful control depends on accurately modeling local geometric configurations and contact-induced transitions. OGBench \emph{Cube} and \emph{Scene}~\cite{park2025ogbench} further evaluate spatially complex manipulation in 3D environments. Finally, \emph{Reacher}, \emph{Finger}, and \emph{Humanoid} from the DeepMind Control suite~\cite{tassa2018deepmind} assess the capability of learned world models under continuous control dynamics.

\subsubsection{Baselines}
We compare our \mname{} against both goal-conditioned policy-model and JEPA-based world-model baselines. The policy-model baselines comprise GCIQL~\cite{kostrikov2021offline} and GCIVL~\cite{park2025ogbench},
which serve as direct references to assess whether explicit world modeling offers additional advantages over purely behavior-level learning in the evaluated tasks.
On the world-model side, we select PLDM~\cite{sobalstress}, DINO-WM~\cite{zhou2024dino}, LeWM~\cite{maes2026leworldmodel}, Sub-JEPA~\cite{zhao2026subjepa}, and SD-JEPA~\cite{thil2026subspace}, all of which are designed to learn latent dynamics directly from pixel observations.
Among them, DINO-WM leverages a pretrained DINOv2 encoder to enhance dynamics modeling with off-the-shelf visual representations, while Sub-JEPA imposes the SigReg objective on latent subspaces, offering a more granular regularization scheme for learning semantically structured representations. SD-JEPA partitions latent representations into progression and content subspaces, applying temporal triplet supervision to the former and SIGReg. to the latter.

\subsubsection{Planning and Evaluation Protocol}
All world-model baselines are evaluated using the same CEM planner and identical planning hyperparameters. Specifically, each CEM iteration samples 300 candidate action sequences and retains the 30 candidates with the lowest planning costs. The action distribution is updated using the empirical mean and variance of the elite candidates over 30 optimization iterations, with an initial variance scale of 1.0.
For all tasks, we use a planning horizon of $H=5$ action blocks, with each block comprising 5 primitive actions. 
Following~\cite{maes2026leworldmodel}, we select the goal state 25 time steps after the initial state.
Evaluation is conducted using six environment seeds:
$\{42,100,2026,3407,1234,4444\}$.
For each method and task, we run 50 episodes per seed, yielding 300 evaluation episodes in total. 
The success rate is computed over all 300 episodes.


\begin{figure*}[t]
\centering
\includegraphics[width=0.95\textwidth]{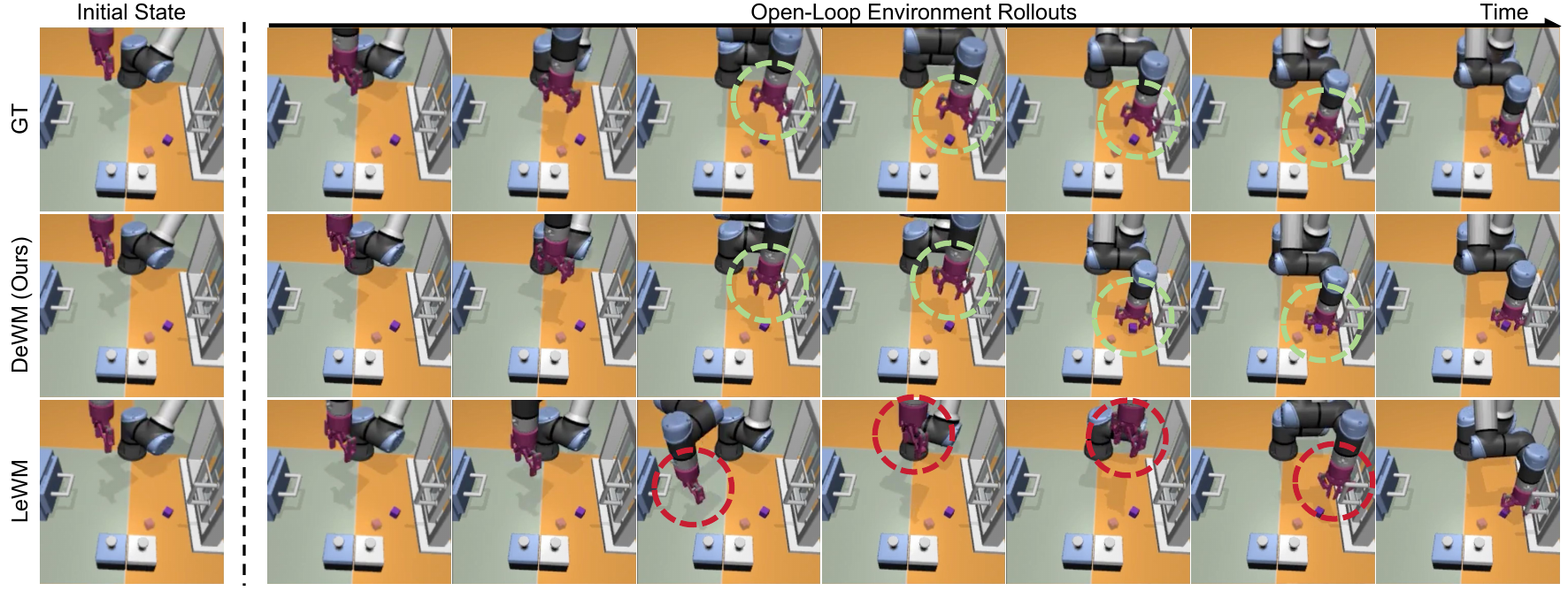}
\caption{
\textbf{Qualitative Comparison of Open-Loop Environment Rollouts} on OGBench \emph{Scene}. All rollouts start from the same initial state. The top row shows the ground-truth trajectory, while the middle and bottom rows show the simulator rollouts obtained by executing action sequences planned with our \mname{} and LeWM, respectively. For each world model, the planner optimizes the complete action sequence from the initial observation, which is then executed open-loop in the simulator without replanning or feedback. The red circles highlight LeWM's pronounced deviation from the ground-truth trajectory during the rollout, whereas the green circles highlight the closer alignment achieved by \mname{}, demonstrating its improved ability to maintain trajectory consistency over extended open-loop execution.
}
\label{fig:qualitative_visualization}
\end{figure*}

\subsection{Planning Performance}
The quantitative results are reported in Tab.~\ref{tab:planning_performance}.
On event-centric tasks such as \emph{Push-T}, \mname{} achieves a success rate of 93.67\%, outperforming LeWM by 9.00 percentage points. This improvement highlights the benefit of preserving fine-grained spatial information when successful manipulation depends on accurately modeling local geometric configurations.
On OGBench tasks, \mname{} further demonstrates strong advantages over all baselines. On \emph{Cube}, it improves upon LeWM and Sub-JEPA by 18.67 and 9.67 percentage points respectively, while matching the performance of DINO-WM. On the more challenging \emph{Scene} task, \mname{} achieves the highest success rate of 58.33\%. These results suggest that explicitly retaining spatially organized features benefits goal-conditioned manipulation in geometrically complex environments.
On the DeepMind Control suite, \mname{} achieves the best results among the compared world models on \emph{Reacher} and \emph{Finger}, indicating that our decomposition does not compromise the model's effectiveness in continuous-control settings.

\textbf{Qualitative Visualization.}
Fig.~\ref{fig:qualitative_visualization} qualitatively compares the action sequences planned by \mname{} and LeWM under open-loop execution. 
%
As shown in the figure, executing the action sequence planned by \mname{} produces a trajectory that remains closer to the ground truth. In contrast, the trajectory induced by LeWM's planned actions exhibits increasingly noticeable deviations at intermediate stages. These observations suggest that \mname{} provides more reliable latent dynamics for goal-conditioned planning, enabling the planner to generate actions that better anticipate future environmental transitions.

\begin{table*}[t]
    \centering
    \renewcommand{\arraystretch}{1.35}
    \caption{\textbf{Variance-Normalized Perturbation Sensitivity and 5-Step Rollout Propagation} on \emph{Push-T}.
    NMSE quantifies the sensitivity of each latent component to the geometric perturbation, while $\Delta$NMSE measures the corresponding change after a 5-step latent rollout. ``\mname{}-TS." and ``\mname{}-SD." denotes the task-state and spatial-detail component of our \mname{}.}
    \label{tab:perturbation_rollout}
    \resizebox{0.9\textwidth}{!}{
    \begin{tabular}{ccccc}
        \toprule
        Perturbation
        & \mname{}-TS. NMSE
        & \mname{}-SD. NMSE
        & \mname{}-TS. $\Delta$NMSE
        & \mname{}-SD. $\Delta$NMSE \\
        \midrule
        Block Angle $+8^\circ$
        & 0.021 & 0.054 & +0.001 & +0.055 \\
        Block Location $+(12,-10)$ px
        & 0.058 & 0.120 & +0.126 & +0.087 \\
        Agent Location (35\% Toward the Block)
        & 0.023 & 0.048 & +0.122 & +0.045 \\
        \bottomrule
    \end{tabular}
    }
\end{table*}

\begin{figure}[t!]
    \centering
    \includegraphics[width=0.9\columnwidth]{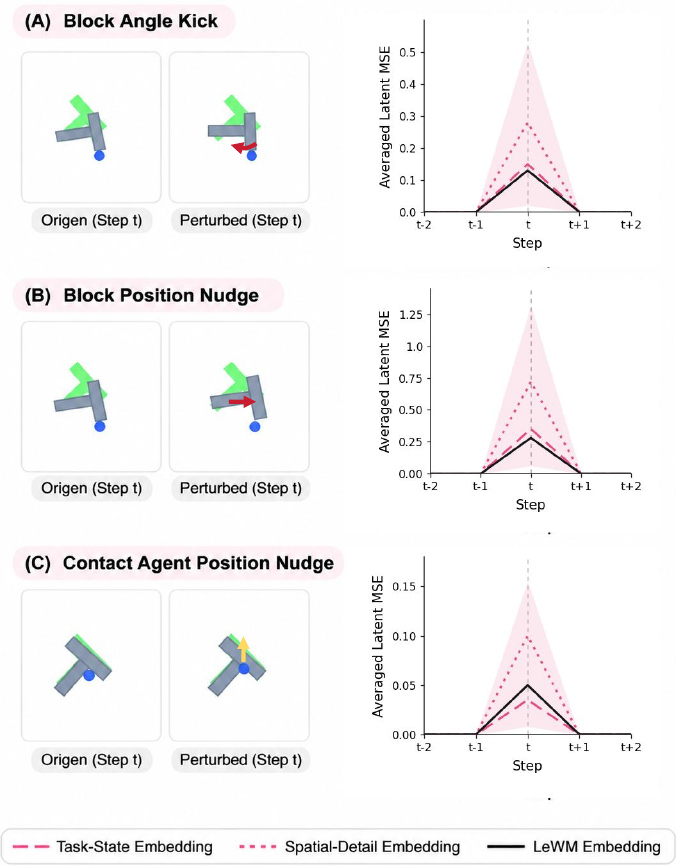}
    \caption{\textbf{Event-Sensitive Perturbation} on \emph{Push-T}.
    The curves report the mean squared difference per latent dimension between the original and perturbed representations. Red arrows indicate perturbations applied to the T-shaped object, whereas yellow arrows indicate perturbations applied to the agent.}
    \label{fig:event_response}
\end{figure}
\subsection{Functional Specialization Analysis}
Planning success measures whether a learned world model supports goal-conditioned control, but does not directly reveal what information is retained in the latent representation. We therefore conduct complementary analyses to examine whether the functionally decoupled representation preserves fine-grained spatial information and responds appropriately to event-sensitive geometric changes.

\subsubsection{Event-Sensitive Perturbation and Its Rollout Propagation}
To investigate the sensitivity of the learned representations to event-sensitive geometric changes, we introduce three types of perturbations to the $t$-step observation of an original \emph{Push-T} trajectory: (i) a $+8^\circ$ rotation of the T-shaped block, (ii) a positional displacement of the T-shaped block by $(12,-10)$ pixels, and (iii) a displacement of the agent by 35\% of the original distance toward the block. Figure~\ref{fig:event_response} illustrates these perturbations and reports the mean squared difference per latent dimension between the original and perturbed representations. 
Across all three perturbation types, the spatial-detail component exhibits consistently stronger responses to these event-sensitive geometric perturbations than both the task-state component and the single representation learned by LeWM. In contrast, the task-state component responds more conservatively, consistent with its dynamics in capturing smooth macroscopic evolution.

We further examine how these perturbation-induced differences evolve during multi-step prediction. Specifically, we propagate the original and perturbed latent representations through their respective learned dynamics for five steps and measure the resulting changes in normalized prediction error. As shown in Tab.~\ref{tab:perturbation_rollout}, the propagation patterns depend on the type of geometric perturbation. For the block-angle perturbation, the spatial-detail component exhibits a substantially larger increase in NMSE than the task-state component (+0.055 \vs +0.001), indicating that angular changes remain particularly salient in the spatial-detail rollout. In contrast, positional perturbations (\ie block- and agent-location perturbations) produce larger increases in the task-state component. 

Taken together, these results reveal complementary and perturbation-dependent response patterns across the two components. The spatial-detail component consistently exhibits stronger sensitivity to initial geometric changes, while the subsequent propagation of perturbation-induced deviations varies according to the type of spatial change. 

\begin{table}[t!]
    \centering
    \renewcommand{\arraystretch}{1.5}
    \caption{\textbf{Physical Probing} on \emph{Push-T}. A lightweight MLP probe is trained on frozen latent representations to predict task-relevant physical variables. DINO-WM uses frozen pretrained DINOv2 features
    whereas LeWM and \mname{} learn their visual representations from scratch.
    }
    \label{tab:physical_probing}
    \resizebox{0.8\linewidth}{!}{
    \begin{tabular}{c c c c}
        \toprule[1pt]
        Property & Method & MSE $\downarrow$ & r $\uparrow$ \\ \hline 
        \multirow{5}{*}{Agent Location} 
        & PLDM & 0.014 & 0.993  \\

        & DINO-WM & 0.003 & \textbf{0.999} \\
        
        & LeWM & 0.004 & 0.998  \\ 
        
        & \mname{}-TS.~(Ours) & 0.004 & 0.998 \\
        & \mname{}-SD.~(Ours) & \textbf{0.002} & \textbf{0.999} \\
        & \mname{}~(Ours) & 0.003 & \textbf{0.999}  \\  \hline 

        \multirow{5}{*}{Block Location} & 
        PLDM & 0.011 & 0.994  \\

        & DINO-WM & 0.002 & 0.999   \\
        
        & LeWM & \textbf{0.001} & \textbf{0.999}  \\ 
        
        & \mname{}-TS.~(Ours) & \textbf{0.001} & \textbf{0.999} \\
        & \mname{}-SD.~(Ours) & \textbf{0.001} & \textbf{0.999} \\
        & \mname{}~(Ours) & \textbf{0.001} & \textbf{0.999} \\   \hline

        \multirow{5}{*}{Block Angle} & 
        PLDM & 0.056 & 0.972  \\

        & DINO-WM & \textbf{0.009} & \textbf{0.995}   \\
        
        & LeWM & 0.021 & 0.990  \\ 
         
        & \mname{}-TS.~(Ours) & 0.016 & 0.991 \\
        & \mname{}-SD.~(Ours) & 0.011 & 0.992 \\
        & \mname{}~(Ours) & 0.011 & 0.992   \\ 
        \bottomrule[1pt]
    \end{tabular}
    }
\end{table}
\subsubsection{Physical Probing}
Following the probing protocol in~\cite{maes2026leworldmodel}, we freeze the visual encoder and train a lightweight MLP probe on \emph{Push-T} to predict three physical variables: agent location, block location, and block angle.
As shown in Table~\ref{tab:physical_probing}, the representation learned by \mname{} retains highly decodable physical information. It achieves the best performance in predicting agent and block locations, while reducing the block-angle prediction error from 0.021 for LeWM to 0.011. Although DINO-WM achieves the lowest error in block-angle prediction, \mname{} remains competitive despite learning its visual representations entirely from scratch, without relying on pretrained priors. These results demonstrate that \mname{} effectively preserves geometric information in its latent representation, which is essential for spatially precise planning.

\begin{table}[t]
    \centering
    \renewcommand{\arraystretch}{1.35}
    \caption{\textbf{Latent Temporal Variation Energies} on \emph{Push-T}.}
    \label{tab:latent_temporal_energy}
    \resizebox{0.9\linewidth}{!}{
    \begin{tabular}{ccccc}
        \toprule
        \multirow{2}{*}{Interval}
        & \multicolumn{2}{c}{Velocity}
        & \multicolumn{2}{c}{Acceleration} \\ \cmidrule(lr){2-3} \cmidrule(lr){4-5} 
        & \mname{}-TS. & \mname{}-SD. & \mname{}-TS. & \mname{}-SD. \\
        \midrule
        0.1 s & 5.21 & 10.70 & 446.95 & 1380.42 \\
        0.5 s & 1.77 & 2.40 & 17.41 & 25.69 \\
        \bottomrule
    \end{tabular}
    }
\end{table}
\subsubsection{Temporal Variation}
We compare the first- and second-order latent change energies of the two components over temporal intervals of 0.1 and 0.5 seconds. As reported in Tab.~\ref{tab:latent_temporal_energy}, the task-state component consistently exhibits lower velocity and acceleration energies than the spatial-detail component at both temporal scales, indicating smoother temporal evolution. In contrast, the spatial-detail representation retains stronger short-timescale variations.

\begin{table}[t!]
    \centering
    \renewcommand{\arraystretch}{1.5}
    \caption{
    Success rates (\%) under different inference-time \textbf{Event--Evolution Planning Modes of \mname{}.}
    }
    \label{tab:planning_modes}
    \resizebox{0.9\linewidth}{!}{
    \begin{tabular}{c c c c c}
        \toprule[1pt]
        Planning Mode & Two-Room & Push-T & Cube & Scene \\
        \midrule
        Evolution-Focused ($\eta = 0$) & 97.67 & 92.00 & 85.33 & 51.00 \\
        Balanced ($\eta = 0.25$) & \textbf{99.00} & 93.67 & \textbf{86.00} & \textbf{58.33} \\
        Event-Enhanced ($\eta = 1$) & 94.00 & \textbf{95.33} & 83.67 & \textbf{58.33} \\
        \bottomrule[1pt]
    \end{tabular}
    }
\end{table}
\subsection{Event--Evolution Planning Modes}
Tab.~\ref{tab:planning_modes} demonstrates that \mname{} can adapt its planning preferences to different task requirements through inference-time modulation, without requiring model retraining.

\textbf{Discussion.} This inference-time adaptability offers an interesting opportunity for agentic robotics. Different stages or types of robotic tasks may require different planning priorities: an agent may favor coherent global task progression during navigation or coarse manipulation, while prioritizing fine-grained spatial accuracy when performing contact-rich interactions. The weighting coefficient $\eta$ provides a simple and flexible interface through which a high-level agent can adjust the underlying world model's planning preferences according to task objectives and environmental context. 
This provides a promising direction for integrating functionally decoupled world models into agent-driven robotic systems.

\subsection{Ablation Study}
\begin{table}[t!]
    \centering
    \renewcommand{\arraystretch}{1.5}
    \caption{\textbf{Representation Decomposition and Dynamics Assignment}. 
    ``Pro.+Out." assigns equal weights to the process and outcome objectives.
    }
    \label{tab:representation_dynamics_ablation}
    \resizebox{\linewidth}{!}{
    \begin{tabular}{c c c |c c}
        \toprule[1pt]
        \makecell{Repre.} &
        \makecell{TS Dynamics}  
        & \makecell{SD Dynamics} 
        & \makecell{Two-Room} 
        & \makecell{Push-T} \\  
        \hline 
        \rowcolor{grey} 
        \multicolumn{5}{c}{\textbf{Single Representation \& Homogeneous Dynamics}} \\
        Single & \multicolumn{2}{c|}{Pure Pro.} & 93.33 & 71.33 \\
        Single & \multicolumn{2}{c|}{Pure Out.} & 82.33 & 89.33 \\ 
        Single & \multicolumn{2}{c|}{Pro.+Out.} & 97.00 & 47.67 \\ \hline
        \rowcolor{grey} 
        \multicolumn{5}{c}{\textbf{Decoupled Representation \& Homogeneous Dynamics}} \\
        Decoupled & Pure Out. & Pure Out. & 80.67 & 86.33 \\
        Decoupled & Pure Out. & Pure Pro. & 86.00 & 86.00 \\
        Decoupled & Pure Pro. & Pure Out. & 92.67 & 88.00 \\ 
        Decoupled & Pure Pro. & Pure Pro. & 95.00 & 86.33 \\ 
        Decoupled & Pro.+Out. & Pro.+Out. & 98.00 & 80.00 \\ \hline
        \rowcolor{grey} 
        \multicolumn{5}{c}{\textbf{Decoupled Representation \& Specialized Dynamics}} \\
        Decoupled & Out.-Oriented & Pro.-Oriented & 95.00 & 45.67 \\
        Decoupled & Pro.-Oriented & Out.-Oriented & \textbf{99.00} & \textbf{93.67} \\
        
        \bottomrule[1pt]
    \end{tabular}
    }
\end{table}

\begin{table}[t]
    \centering
    \renewcommand{\arraystretch}{1.35}
    \caption{\textbf{Model Capacity Comparison}. \mname{}~(Single) denotes a single-branch variant that concatenates the 192-dimensional task-state and 128-dimensional spatial-detail features into a unified 320-dimensional representation, which is modeled by a subsequent single predictor.}
    \label{tab:model_capacity}
    \resizebox{\linewidth}{!}{
    \begin{tabular}{cccc}
        \toprule
        Method
        & \makecell{Encoder Params \\ (M)  $\downarrow$}
        & \makecell{Predictor Params \\ (M)  $\downarrow$}
        & \makecell{Total Params \\ (M)  $\downarrow$} \\
        \midrule
        LeWM
        & 6.29 & 11.58 & 18.03 \\
        DINO-WM
        & 22.06 & 19.70 & 41.75 \\
        DeWM
        & 6.71 & 19.48 & 26.62 \\
        DeWM (Single)
        & 6.71 & 21.39 & 28.10 \\
        \bottomrule
    \end{tabular}
    }
\end{table}
\subsubsection{Functional Decomposition and Specialized Dynamics}
We compare \mname{} with a capacity-controlled single-representation baseline. For this baseline, the 192-dimensional task-state component and the 128-dimensional spatial-detail component are concatenated into a 320-dimensional feature, while the visual encoder and projection heads remain unchanged. Its dynamics predictor consists of a single six-layer Transformer with a hidden dimension of 320, whereas \mname{} employs two independently parameterized six-layer predictors with hidden dimensions of 192 and 128, respectively.
As reported in Tab.~\ref{tab:model_capacity}, the decoupled architecture has fewer predictor parameters than its single-branch counterpart. Despite its lower predictor capacity, \mname{} achieves substantially better planning performance, as shown in Tab.~\ref{tab:representation_dynamics_ablation}. 
This comparison suggests that the performance gains are not simply a result of increased model capacity, but rather stem from functionally decomposing the latent representation and modeling its components with specialized dynamics predictors.
We further investigate how the assignment of dynamics objectives affects the effectiveness of representation decomposition. As shown in Tab.~\ref{tab:representation_dynamics_ablation}, assigning process-oriented dynamics to the task-state component and outcome-oriented dynamics to the spatial-detail component yields the best performance on both tasks. Reversing this assignment leads to a pronounced performance drop, particularly on \emph{Push-T}. Moreover, the proposed specialized weighting of the two objectives consistently outperforms configurations using either objective alone or assigning equal weights to both objectives across the two branches. For instance, compared with the homogeneous Pro.+Out. configuration, the proposed assignment improves success rates from 80.00\% to 93.67\% on \emph{Push-T}. These results highlight that the effectiveness of functional decomposition depends on aligning their dynamics supervision with distinct functional roles.

\begin{figure}[t]
    \centering
    \includegraphics[width=0.85\columnwidth]{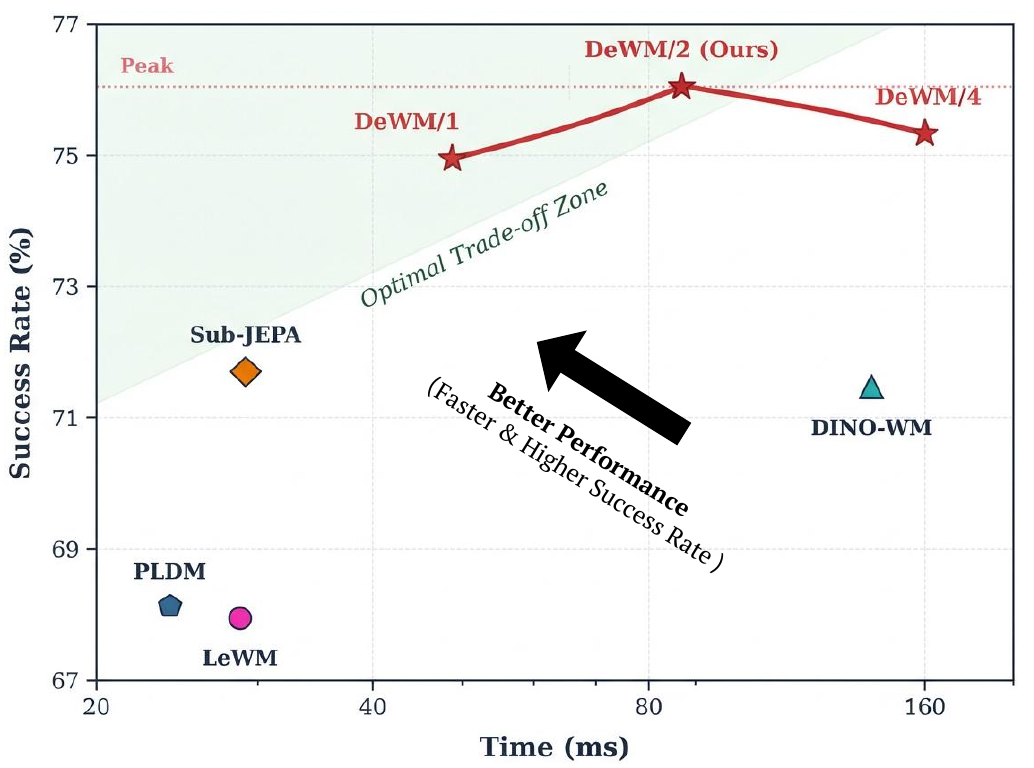}
    \caption{
    \textbf{Performance \vs Efficiency.}
        ``Success Rate" is averaged over all tasks in Tab.~\ref{tab:planning_performance}, while ``Time" denotes the average latency required to produce one action. \mname$/(K\in\{1,2,4\})$ uses $K$ Euler integration steps per latent transition.
    }
    \label{fig:efficiency}
\end{figure}
\subsubsection{Computational Efficiency}
For latency measurements, all methods are evaluated on a single NVIDIA RTX 4090 GPU. We perform 10 warm-up runs followed by 20 measured runs. The reported latency is calculated by dividing the complete CEM execution time (including visual encoding and planning search) by the the number of actions in each planning horizon. As shown in Fig.~\ref{fig:efficiency}, \mname{} achieves a favorable trade-off between planning performance and computational efficiency, substantially outperforming LeWM and Sub-JEPA while remaining considerably more efficient than DINO-WM.

\section{Conclusion}
We presented \mname{}, a reconstruction-free latent world model that functionally decomposes predictive representations into task-state and spatial-detail components. To accommodate their distinct temporal properties, \mname{} employs independently parameterized, action-conditioned velocity-field networks and specializes their learning objectives through asymmetric process-level velocity matching and integrated outcome supervision. 
%
Further analyses provide evidence for the distinct functional roles of each component: the task-state component exhibits stronger task-progression information and smoother temporal variation, whereas the spatial-detail component is more responsive to localized geometric changes and better captures event-sensitive physical transitions. These findings highlight the importance of aligning dynamics supervision with the functional and temporal characteristics of predictive representations. Moreover, the proposed decomposition supports configurable \emph{Event--Evolution Planning Modes}, through which the planner can modulate the relative contributions of the two components at inference time without retraining.


\bibliographystyle{IEEEtran}
\bibliography{DeWM}

\begin{thebibliography}{10}
\providecommand{\url}[1]{#1}
\csname url@samestyle\endcsname
\providecommand{\newblock}{\relax}
\providecommand{\bibinfo}[2]{#2}
\providecommand{\BIBentrySTDinterwordspacing}{\spaceskip=0pt\relax}
\providecommand{\BIBentryALTinterwordstretchfactor}{4}
\providecommand{\BIBentryALTinterwordspacing}{\spaceskip=\fontdimen2\font plus
\BIBentryALTinterwordstretchfactor\fontdimen3\font minus \fontdimen4\font\relax}
\providecommand{\BIBforeignlanguage}[2]{{%
\expandafter\ifx\csname l@#1\endcsname\relax
\typeout{** WARNING: IEEEtran.bst: No hyphenation pattern has been}%
\typeout{** loaded for the language `#1'. Using the pattern for}%
\typeout{** the default language instead.}%
\else
\language=\csname l@#1\endcsname
\fi
#2}}
\providecommand{\BIBdecl}{\relax}
\BIBdecl

\bibitem{zhou2024dino}
G.~Zhou, H.~Pan, Y.~LeCun, and L.~Pinto, ``Dino-wm: World models on pre-trained visual features enable zero-shot planning,'' \emph{arXiv preprint arXiv:2411.04983}, 2024.

\bibitem{garrido2024learning}
Q.~Garrido, M.~Assran, N.~Ballas, A.~Bardes, L.~Najman, and Y.~LeCun, ``Learning and leveraging world models in visual representation learning,'' \emph{arXiv preprint arXiv:2403.00504}, 2024.

\bibitem{assran2023selfsupervisedlearningimagesjointembedding}
\BIBentryALTinterwordspacing
M.~Assran, Q.~Duval, I.~Misra, P.~Bojanowski, P.~Vincent, M.~Rabbat, Y.~LeCun, and N.~Ballas, ``Self-supervised learning from images with a joint-embedding predictive architecture,'' 2023. [Online]. Available: \url{https://arxiv.org/abs/2301.08243}
\BIBentrySTDinterwordspacing

\bibitem{assran2025v}
M.~Assran, A.~Bardes, D.~Fan, Q.~Garrido, R.~Howes, M.~Muckley, A.~Rizvi, C.~Roberts, K.~Sinha, A.~Zholus \emph{et~al.}, ``V-jepa 2: Self-supervised video models enable understanding, prediction and planning,'' \emph{arXiv preprint arXiv:2506.09985}, 2025.

\bibitem{sobalstress}
V.~Sobal, W.~Zhang, K.~Cho, R.~Balestriero, T.~G. Rudner, and Y.~LeCun, ``Stress-testing offline reward-free reinforcement learning: A case for planning with latent dynamics models,'' in \emph{7th Robot Learning Workshop: Towards Robots with Human-Level Abilities}, 2025.

\bibitem{nam2026causal}
H.~Nam, Q.~Le~Lidec, L.~Maes, Y.~LeCun, and R.~Balestriero, ``Causal-jepa: Learning world models through object-level latent interventions,'' \emph{arXiv e-prints}, pp. arXiv--2602, 2026.

\bibitem{maes2026leworldmodel}
L.~Maes, Q.~L. Lidec, D.~Scieur, Y.~LeCun, and R.~Balestriero, ``Leworldmodel: Stable end-to-end joint-embedding predictive architecture from pixels,'' \emph{arXiv preprint arXiv:2603.19312}, 2026.

\bibitem{finn2017deep}
C.~Finn and S.~Levine, ``Deep visual foresight for planning robot motion,'' in \emph{2017 IEEE international conference on robotics and automation (ICRA)}.\hskip 1em plus 0.5em minus 0.4em\relax IEEE, 2017, pp. 2786--2793.

\bibitem{ha2018worldmodels}
\BIBentryALTinterwordspacing
D.~Ha and J.~Schmidhuber, ``Recurrent world models facilitate policy evolution,'' in \emph{Advances in Neural Information Processing Systems 31}.\hskip 1em plus 0.5em minus 0.4em\relax Curran Associates, Inc., 2018, pp. 2451--2463, \url{https://worldmodels.github.io}. [Online]. Available: \url{https://papers.nips.cc/paper/7512-recurrent-world-models-facilitate-policy-evolution}
\BIBentrySTDinterwordspacing

\bibitem{kaiser2019model}
L.~Kaiser, M.~Babaeizadeh, P.~Milos, B.~Osinski, R.~H. Campbell, K.~Czechowski, D.~Erhan, C.~Finn, P.~Kozakowski, S.~Levine \emph{et~al.}, ``Model-based reinforcement learning for atari,'' \emph{arXiv preprint arXiv:1903.00374}, 2019.

\bibitem{schrittwieser2020mastering}
J.~Schrittwieser, I.~Antonoglou, T.~Hubert, K.~Simonyan, L.~Sifre, S.~Schmitt, A.~Guez, E.~Lockhart, D.~Hassabis, T.~Graepel \emph{et~al.}, ``Mastering atari, go, chess and shogi by planning with a learned model,'' \emph{Nature}, vol. 588, no. 7839, pp. 604--609, 2020.

\bibitem{bruce2024genie}
J.~Bruce, M.~D. Dennis, A.~Edwards, J.~Parker-Holder, Y.~Shi, E.~Hughes, M.~Lai, A.~Mavalankar, R.~Steigerwald, C.~Apps \emph{et~al.}, ``Genie: Generative interactive environments,'' in \emph{Forty-first International Conference on Machine Learning}, 2024.

\bibitem{hafner2019dream}
D.~Hafner, T.~Lillicrap, J.~Ba, and M.~Norouzi, ``Dream to control: Learning behaviors by latent imagination,'' \emph{arXiv preprint arXiv:1912.01603}, 2019.

\bibitem{hafner2019learning}
D.~Hafner, T.~Lillicrap, I.~Fischer, R.~Villegas, D.~Ha, H.~Lee, and J.~Davidson, ``Learning latent dynamics for planning from pixels,'' in \emph{International conference on machine learning}.\hskip 1em plus 0.5em minus 0.4em\relax PMLR, 2019, pp. 2555--2565.

\bibitem{hafner2020dreamerv2}
D.~Hafner, T.~Lillicrap, M.~Norouzi, and J.~Ba, ``Mastering atari with discrete world models,'' \emph{arXiv preprint arXiv:2010.02193}, 2020.

\bibitem{hafner2025dreamerv3}
D.~Hafner, J.~Pasukonis, J.~Ba, and T.~Lillicrap, ``Mastering diverse control tasks through world models,'' \emph{Nature}, pp. 1--7, 2025.

\bibitem{micheli2022transformers}
V.~Micheli, E.~Alonso, and F.~Fleuret, ``Transformers are sample-efficient world models,'' \emph{arXiv preprint arXiv:2209.00588}, 2022.

\bibitem{NEURIPS2024_6bdde037}
\BIBentryALTinterwordspacing
E.~Alonso, A.~Jelley, V.~Micheli, A.~Kanervisto, A.~Storkey, T.~Pearce, and F.~Fleuret, ``Diffusion for world modeling: Visual details matter in atari,'' in \emph{Advances in Neural Information Processing Systems}, A.~Globerson, L.~Mackey, D.~Belgrave, A.~Fan, U.~Paquet, J.~Tomczak, and C.~Zhang, Eds., vol.~37.\hskip 1em plus 0.5em minus 0.4em\relax Curran Associates, Inc., 2024, pp. 58\,757--58\,791. [Online]. Available: \url{https://proceedings.neurips.cc/paper_files/paper/2024/file/6bdde0373d53d4a501249547084bed43-Paper-Conference.pdf}
\BIBentrySTDinterwordspacing

\bibitem{bardes2024revisiting}
A.~Bardes, Q.~Garrido, J.~Ponce, X.~Chen, M.~Rabbat, Y.~LeCun, M.~Assran, and N.~Ballas, ``Revisiting feature prediction for learning visual representations from video,'' \emph{arXiv preprint arXiv:2404.08471}, 2024.

\bibitem{zhao2026subjepa}
\BIBentryALTinterwordspacing
K.~Zhao, D.~Nie, Y.~Lin, Z.~Luo, Y.~Gu, D.-P. Fan, and D.~Zeng, ``Sub-jepa: Subspace gaussian regularization for stable end-to-end world models,'' 2026. [Online]. Available: \url{https://arxiv.org/abs/2605.09241}
\BIBentrySTDinterwordspacing

\bibitem{thil2026subspace}
L.~Thil, J.~Read, R.~Kaddah, and G.~Doquet, ``Subspace-decomposed jepas: Disentangling progression and content in latent world models,'' \emph{arXiv preprint arXiv:2605.31111}, 2026.

\bibitem{florence2018denseobjectnets}
\BIBentryALTinterwordspacing
P.~R. Florence, L.~Manuelli, and R.~Tedrake, ``Dense object nets: Learning dense visual object descriptors by and for robotic manipulation,'' 2018. [Online]. Available: \url{https://arxiv.org/abs/1806.08756}
\BIBentrySTDinterwordspacing

\bibitem{zeng2021transporter}
\BIBentryALTinterwordspacing
A.~Zeng, P.~Florence, J.~Tompson, S.~Welker, J.~Chien, M.~Attarian, T.~Armstrong, I.~Krasin, D.~Duong, A.~Wahid, V.~Sindhwani, and J.~Lee, ``Transporter networks: Rearranging the visual world for robotic manipulation,'' 2022. [Online]. Available: \url{https://arxiv.org/abs/2010.14406}
\BIBentrySTDinterwordspacing

\bibitem{shridhar2022cliport}
\BIBentryALTinterwordspacing
M.~Shridhar, L.~Manuelli, and D.~Fox, ``Cliport: What and where pathways for robotic manipulation,'' 2021. [Online]. Available: \url{https://arxiv.org/abs/2109.12098}
\BIBentrySTDinterwordspacing

\bibitem{mo2021where2act}
\BIBentryALTinterwordspacing
K.~Mo, L.~Guibas, M.~Mukadam, A.~Gupta, and S.~Tulsiani, ``Where2act: From pixels to actions for articulated 3d objects,'' 2021. [Online]. Available: \url{https://arxiv.org/abs/2101.02692}
\BIBentrySTDinterwordspacing

\bibitem{shridhar2023peract}
\BIBentryALTinterwordspacing
M.~Shridhar, L.~Manuelli, and D.~Fox, ``Perceiver-actor: A multi-task transformer for robotic manipulation,'' 2022. [Online]. Available: \url{https://arxiv.org/abs/2209.05451}
\BIBentrySTDinterwordspacing

\bibitem{huang2023voxposer}
\BIBentryALTinterwordspacing
W.~Huang, C.~Wang, R.~Zhang, Y.~Li, J.~Wu, and L.~Fei-Fei, ``Voxposer: Composable 3d value maps for robotic manipulation with language models,'' 2023. [Online]. Available: \url{https://arxiv.org/abs/2307.05973}
\BIBentrySTDinterwordspacing

\bibitem{xiao2022mvp}
\BIBentryALTinterwordspacing
T.~Xiao, I.~Radosavovic, T.~Darrell, and J.~Malik, ``Masked visual pre-training for motor control,'' 2022. [Online]. Available: \url{https://arxiv.org/abs/2203.06173}
\BIBentrySTDinterwordspacing

\bibitem{nair2023r3m}
\BIBentryALTinterwordspacing
S.~Nair, A.~Rajeswaran, V.~Kumar, C.~Finn, and A.~Gupta, ``R3m: A universal visual representation for robot manipulation,'' 2022. [Online]. Available: \url{https://arxiv.org/abs/2203.12601}
\BIBentrySTDinterwordspacing

\bibitem{ma2023vip}
\BIBentryALTinterwordspacing
Y.~J. Ma, S.~Sodhani, D.~Jayaraman, O.~Bastani, V.~Kumar, and A.~Zhang, ``Vip: Towards universal visual reward and representation via value-implicit pre-training,'' 2023. [Online]. Available: \url{https://arxiv.org/abs/2210.00030}
\BIBentrySTDinterwordspacing

\bibitem{lipman2022flow}
Y.~Lipman, R.~T. Chen, H.~Ben-Hamu, M.~Nickel, and M.~Le, ``Flow matching for generative modeling,'' \emph{arXiv preprint arXiv:2210.02747}, 2022.

\bibitem{liu2022flow}
X.~Liu, C.~Gong, and Q.~Liu, ``Flow straight and fast: Learning to generate and transfer data with rectified flow,'' \emph{arXiv preprint arXiv:2209.03003}, 2022.

\bibitem{tong2023improving}
A.~Tong, K.~Fatras, N.~Malkin, G.~Huguet, Y.~Zhang, J.~Rector-Brooks, G.~Wolf, and Y.~Bengio, ``Improving and generalizing flow-based generative models with minibatch optimal transport,'' \emph{arXiv preprint arXiv:2302.00482}, 2023.

\bibitem{albergo2023building}
\BIBentryALTinterwordspacing
M.~S. Albergo and E.~Vanden-Eijnden, ``Building normalizing flows with stochastic interpolants,'' 2023. [Online]. Available: \url{https://arxiv.org/abs/2209.15571}
\BIBentrySTDinterwordspacing

\bibitem{albergo2025stochastic}
\BIBentryALTinterwordspacing
M.~S. Albergo, N.~M. Boffi, and E.~Vanden-Eijnden, ``Stochastic interpolants: A unifying framework for flows and diffusions,'' 2025. [Online]. Available: \url{https://arxiv.org/abs/2303.08797}
\BIBentrySTDinterwordspacing

\bibitem{chen2024flowgeometry}
\BIBentryALTinterwordspacing
R.~T.~Q. Chen and Y.~Lipman, ``Flow matching on general geometries,'' 2024. [Online]. Available: \url{https://arxiv.org/abs/2302.03660}
\BIBentrySTDinterwordspacing

\bibitem{dao2023flow}
Q.~Dao, H.~Phung, B.~Nguyen, and A.~Tran, ``Flow matching in latent space,'' \emph{arXiv preprint arXiv:2307.08698}, 2023.

\bibitem{Murillo-GonzálezA-RSS-25}
A.~Murillo-González and L.~Liu, ``{Action Flow Matching for Continual Robot Learning},'' in \emph{Proceedings of Robotics: Science and Systems}, Los Angeles, CA, USA, June 2025.

\bibitem{li2026causal}
L.~Li, Q.~Zhang, Y.~Luo, S.~Yang, R.~Wang, F.~Han, M.~Yu, Z.~Gao, N.~Xue, X.~Zhu \emph{et~al.}, ``Causal world modeling for robot control,'' \emph{arXiv preprint arXiv:2601.21998}, 2026.

\bibitem{tian2026vt}
S.~Tian, Y.~Zheng, Y.~Zheng, S.~Gu, Y.~Zang, Y.~Qin, W.~Li, H.~Li, W.~Ding, and D.~Zhao, ``Vt-wam: Visual-tactile world action model for contact-rich manipulation,'' \emph{arXiv preprint arXiv:2607.02503}, 2026.

\bibitem{ye2026gigaworld}
A.~Ye, B.~Wang, C.~Ni, G.~Huang, G.~Zhao, H.~Li, H.~Li, J.~Li, J.~Lv, J.~Liu \emph{et~al.}, ``Gigaworld-policy: An efficient action-centered world--action model,'' \emph{arXiv preprint arXiv:2603.17240}, 2026.

\bibitem{kostrikov2021offline}
I.~Kostrikov, A.~Nair, and S.~Levine, ``Offline reinforcement learning with implicit q-learning,'' \emph{arXiv preprint arXiv:2110.06169}, 2021.

\bibitem{park2025ogbench}
S.~Park, K.~Frans, B.~Eysenbach, and S.~Levine, ``Ogbench: Benchmarking offline goal-conditioned rl,'' in \emph{International Conference on Learning Representations}, vol. 2025, 2025, pp. 94\,937--94\,982.

\bibitem{tassa2018deepmind}
Y.~Tassa, Y.~Doron, A.~Muldal, T.~Erez, Y.~Li, D.~d.~L. Casas, D.~Budden, A.~Abdolmaleki, J.~Merel, A.~Lefrancq \emph{et~al.}, ``Deepmind control suite,'' \emph{arXiv preprint arXiv:1801.00690}, 2018.

\end{thebibliography}

\vfill

\end{document}